\pdfoutput=1

\documentclass[11pt]{article}

\usepackage[preprint]{coling}

\usepackage{times}
\usepackage{latexsym}

\usepackage[T1]{fontenc}

\usepackage[utf8]{inputenc}

\usepackage{microtype}

\usepackage{inconsolata}

\usepackage{graphicx}

\usepackage{algorithmic,algorithm}
\renewcommand{\algorithmiccomment}[1]{\bgroup\hfill$\triangleright$~#1\egroup}
\usepackage[linguistics]{forest} 
\usepackage{synttree}
\usepackage{subcaption}
\usepackage{tikz-dependency}
\usepackage[cjk]{kotex}

\usepackage{amsmath,amssymb}

\usepackage{multirow}
\usepackage{float}
\usepackage{booktabs}
\usepackage[table]{xcolor}

\usepackage{listings}
\usepackage{textcomp}
\definecolor{codeKeyword}{HTML}{2456A6}
\definecolor{codeString}{HTML}{23734D}
\definecolor{codeComment}{HTML}{6B7280}
\definecolor{codeBackground}{HTML}{F7F8FA}
\definecolor{codeFrame}{HTML}{D7DCE2}
\lstdefinestyle{python}{
    language=Python,
    basicstyle=\footnotesize\ttfamily,
    keywordstyle=\color{codeKeyword}\bfseries,
    stringstyle=\color{codeString},
    commentstyle=\color{codeComment},
    backgroundcolor=\color{codeBackground},
    rulecolor=\color{codeFrame},
    frame=single,
    framerule=0.3pt,
    framesep=4pt,
    columns=fullflexible,
    keepspaces=true,
    showstringspaces=false,
    breaklines=true,
    upquote=true,
    escapeinside={(*@}{@*)}
}

\usepackage{langsci-gb4e}

\title{K-Morph = K-POS + K-Surf\\ 
Korean morphological analysis and generation}

\author{
Jungyeul Park\raisebox{-0.1\height}  {\includegraphics[height=0.7em]{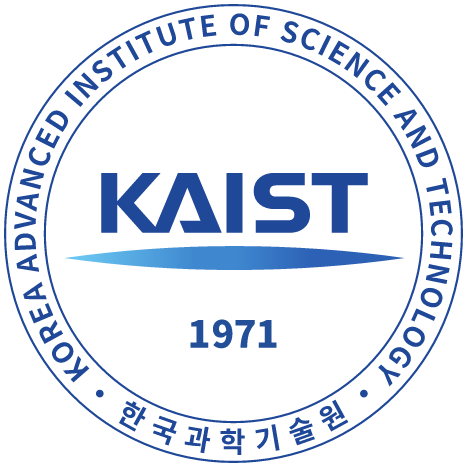}}$\dagger$\thanks{Corresponding authors. $\dagger$Equally contributed authors.} \quad
Won Jun Oh\raisebox{-0.1\height}  {\includegraphics[height=0.7em]{KAIST}}$\dagger$ \quad KyungTae Lim\raisebox{-0.1\height}  {\includegraphics[height=0.7em]{KAIST}}$^{*}$\quad Chulwoo Park\raisebox{-0.1\height}  {\includegraphics[height=0.7em]{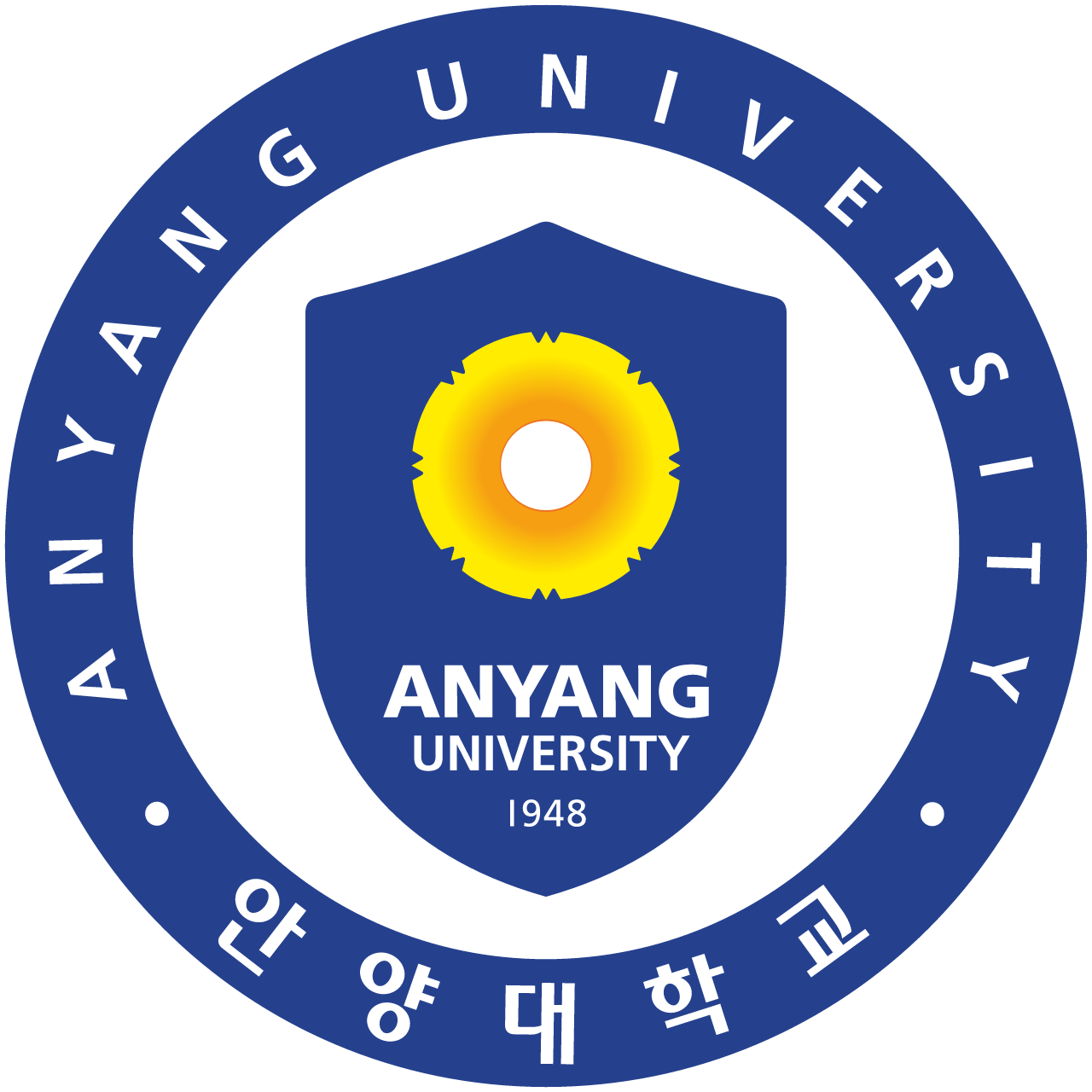}}$^{*}$\\
\raisebox{-0.1\height}{\includegraphics[height=0.9em]{KAIST}} Korea Advanced Institute of Science \& Technology, Daejeon, South Korea\\
\raisebox{-0.1\height}{\includegraphics[height=0.9em]{anyang}} Anyang University, Anyang, South Korea\\
\url{https://pypi.org/project/korean-nlp/}
}

\begin{document}
\maketitle

\begin{abstract}
We present K-Morph, the morphological component of the K-NLP Python library, combining K-POS for morphological analysis and morpheme-level POS tagging with K-Surf for surface generation under the Sejong, KAIST, and Penn Korean annotation schemes. To our knowledge, K-NLP is the first Python library to integrate analysis and generation for all three native representations through a common interface. These schemes differ in morpheme boundaries, grammatical categories, and canonical forms; preserving these distinctions is essential for processing text according to the selected corpus conventions. K-POS constructs analyses through inverse realization rules and a Hangul-letter chart, verifies them by forward generation, and ranks them using contextual features and a fine-tuned Kanana model. K-Surf generates written sentences from tagged or untagged morpheme sequences, using argument evidence and corpus-derived preferences to select lexical realization classes. Exact full-analysis accuracy reaches 94.01\%, 84.67\%, and 89.83\% on Sejong, KAIST, and Penn, respectively. Gold-input generation reaches 99.75\%, 99.74\%, and 98.59\% when supported spelling variants are accepted. The demonstration shows how annotation choices affect morphological analysis and how the resulting representations support text generation and grammatical editing.
\end{abstract}

\section{Introduction}
\label{sec:introduction}

Korean morphological analysis recovers grammatical structure that is partly obscured by the written form. An \textit{eojeol} (`orthographic spacing unit') can contain a lexical stem, derivational material, and several particles or predicate endings. In 나섰다 \textit{naseotda} (`stepped forward'), for example, the Sejong analysis is \texttt{나서/VV+었/EP+다/EF}. It identifies the verb stem, past ending, and final ending, although the stem and past ending share material within the written syllable 섰. Morphological analysis and POS tagging therefore recover canonical forms, their boundaries, and their grammatical categories together.

The representation being recovered depends on the annotation scheme. Sejong, KAIST, and Penn Korean differ in where they place morpheme boundaries, how they classify grammatical material, and which canonical forms they record \citep{choi-EtAl:1994,kim-kim:1995,han-han:2001,han-EtAl:2002,park-tyers:2019:LAW}. A derived predicate can be represented as a base followed by a derivational suffix or as a single stem. Copular and ending material can likewise receive different segmentations and categories. These decisions affect lexical retrieval, the interpretation of derivation and inflection, and compatibility with downstream corpus annotations. Users consequently need to know which representation a system produces and how its conventions differ from those of their target resource.

Surface generation makes these analyses usable for producing text. Replacing the final ending in the analysis above with 습니다 \textit{seumnida} (`formal polite declarative') should produce 나섰습니다 \textit{naseotseumnida} (`stepped forward', formal polite). Generation requires contraction, stem alternation, irregular conjugation, and the selection of appropriate particle and ending allomorphs. Corpus conventions matter here as well: a stored representative morpheme can require a different surface allomorph in its host environment. Supporting generation from each scheme therefore requires interpreting its canonical forms and grammatical distinctions.

We present K-Morph, the morphological component of the K-NLP Python library. The \texttt{kmorph} package groups the \texttt{kpos} and \texttt{ksurf} modules under \texttt{k\_nlp.kmorph}. To our knowledge, K-NLP is the first Python library to provide both morphological analysis and surface generation for the native Sejong, KAIST, and Penn Korean representations through a common interface. K-POS predicts the boundaries, canonical morphemes, and POS tags associated with the selected scheme. K-Surf accepts those analyses and generates written sentences while preserving the distinctions encoded by their annotation conventions. Users can select a scheme explicitly, inspect its analyses, and generate text from original or edited morpheme sequences.

A shared symbolic grammar connects the two operations. During analysis, inverse realization rules and productive guesses propose morphemes within a Hangul-letter chart. Forward generation checks whether a proposed sequence is compatible with the observed spelling, and contextual features and Kanana scores select among the surviving analyses. During generation, sentence context helps identify lexemes whose realization classes yield different forms from otherwise identical morpheme--tag sequences. The demonstration brings these operations together: users compare analyses across annotation schemes, inspect differences in boundaries and categories, and generate surface forms after changing grammatical material.

\section{Linguistic basis and annotation schemes}
\label{sec:linguistic-basis}

\subsection{What the POS tagger recovers}
\label{sec:pos-representation}

K-POS associates each written eojeol with an ordered sequence of canonical form--tag pairs. The tags classify the morphemes recognized by the selected annotation scheme, including lexical stems, derivational affixes, particles, and endings.

The distinction between a base and the stem entering inflection is important. In the Sejong analysis of 필요하다 \textit{piryohada} (`is necessary'), \texttt{필요/NNG+하/XSA} forms an adjectival stem, followed by \texttt{다/EF}. The noun tag classifies the base, while the derivational suffix identifies the formation of the adjective.

Functional morphemes also require contextual classification. KAIST can assign \texttt{ecc} to 고 \textit{go} in coordination and \texttt{ecx} when it links a predicate to an auxiliary. Sejong uses the broader \texttt{EC} category in corresponding constructions. POS tagging thus recovers how a morpheme combines with its host and participates in the surrounding construction.

\subsection{Preserving annotation differences}
\label{sec:annotation-schemes}

The three schemes provide distinct morphological analyses \citep{choi-EtAl:1994,kim-kim:1995,han-han:2001,han-EtAl:2002,park-tyers:2019:LAW}. Table~\ref{tab:annotation-schemes} illustrates differences in boundaries and categories using attested analyses from separate corpus contexts.

\begin{table*}
\centering
\footnotesize
\begin{tabular}{@{}r
lll
@{}}
\toprule
Written form & Sejong & KAIST & Penn Korean \\
\midrule
필요하다 &
\texttt{필요/NNG+하/XSA+다/EF} &
\texttt{필요하/paa+다/ef} &
\texttt{필요/NNC+하/XSJ+다/EFN} \\
계획이라는 &
\texttt{계획/NNG+이/VCP+라는/ETM} &
\texttt{계획/ncpa+이/jp+라는/etm} &
\texttt{계획/NNC+이라는/PAN} \\
없다고 &
\texttt{없/VA+다고/EC} &
\texttt{없/paa+다고/ecs} &
\texttt{없/VJ+다/EFN+고/PAD} \\
\bottomrule
\end{tabular}
\caption{Attested annotation differences for 필요하다 \textit{piryohada} (`is necessary'), 계획이라는 \textit{gyehoegiraneun} (`that it is a plan', adnominal), and 없다고 \textit{eopdago} (`that there is none'). These examples illustrate corpus conventions rather than fixed conversions between tagsets.}
\label{tab:annotation-schemes}
\end{table*}

KAIST can record the derived adjective as a single stem, although it also attests a split analysis. Penn Korean can group copular and adnominal material as \texttt{이라는/PAN}, while separating declarative and quotative material in reported speech. Segmentation differences therefore depend on the construction and can also occur within a resource.

The annotated accusative form introduces another distinction. An attested Penn Korean analysis of 민주화를 \textit{minjuhwareul} (`democratization', accusative) is \texttt{민주/NNC+화/XSF+을/PCA}. The stored accusative form 을 \textit{eul} corresponds to surface 를 \textit{reul}. K-Morph preserves the native sequence and selects its surface allomorph during realization.

Separate corpus models estimate native morpheme inventories, tag distributions, and contextual preferences. Adapters supply the categories and forms required by the shared grammar. Their operation leaves the returned native analysis intact. Selecting an annotation scheme consequently determines the boundaries and canonical forms being predicted, as well as the tag inventory.

\section{Morphological analysis and surface realization}
\label{sec:method}

\subsection{Shared realization rules}
\label{sec:realization-rules}

K-Surf applies explicit rules for contraction, stem alternation, irregular conjugation, and grammatical-marker realization. Each rule has a detector that checks its application conditions using adjacent morphemes, their categories, and lexical realization classes. Hangul syllables are decomposed when a rule requires access to their onset, vowel, or coda, and the resulting letters are composed into written syllables.

We developed the rules and detectors following the Korean orthographic regulations published by the National Institute of Korean Language.\footnote{\url{https://kornorms.korean.go.kr/}} We compiled the predicate lists used by these rules from entries in the Standard Korean Language Dictionary.\footnote{\url{https://stdict.korean.go.kr/}} We checked the rules and detectors on samples of morphologically annotated eojeols and revised them accordingly. For alternative spellings of the same lexical reading, we retained variant rules supported by Korean orthography and forms attested elsewhere in the corpus.

The canonical--surface distinction follows established work on two-level morphology \citep{koskenniemi1983,kim-EtAl:1994:COLING}. Klex provides a Korean precedent for bidirectional analysis and generation through a lexical transducer.\footnote{\url{https://catalog.ldc.upenn.edu/LDC2004L01}} K-Morph implements the relation through a rule-based realizer and an inverse chart, supplemented by corpus-specific annotation preferences.

\subsection{Chart-based candidate generation}
\label{sec:chart}

K-POS first estimates a coarse eojeol category from spelling and up to two neighboring eojeols on either side. This preference guides proposals for lexical stems and functional material. The returned tags remain native morpheme-level categories.

K-POS uses chart-based search, as in our earlier Korean POS tagger \citep{hong:2009,park-hong-cha:2016:PACLIC}. Its chart is indexed by decomposed Hangul letter positions. A boundary can consequently occur inside a written syllable: 한 \textit{han} (`do', adnominal) can supply 하 \textit{ha} (`do') and ㄴ \textit{n} (`adnominal').

Chart arcs represent direct morpheme matches, inverse realization templates, and productive guesses. The inverse templates index spellings obtained by applying forward rules to stem--ending combinations. An arc can recover several morphemes from one surface span, including material without an independent written segment. Unchanged ending tails are recovered separately.

Productive proposals cover unseen stems, nouns, proper names, and functional form--tag combinations. They use the coarse category, possible host categories, and observed particle and ending components. Morpheme frequencies and tag transitions guide beam pruning. Completed paths undergo forward checking against the observed spelling and supported variants. All reported chart experiments disable whole-eojeol analysis lookup.

\subsection{Contextual POS selection}
\label{sec:disambiguation}

Spelling compatibility leaves grammatical ambiguities unresolved. In 나는 \textit{naneun}, \texttt{나/NP+는/JX} identifies a pronoun with topic marking, while \texttt{날/VV+는/ETM} identifies a verb in an adnominal form. The construction 하늘을 나는 새 \textit{haneureul naneun sae} (`a bird flying in the sky') supports the latter analysis.

The contextual linear ranker uses candidate forms and categories, native tag transitions, and provisional analyses of neighboring eojeols. Kanana supplies additional scores for the shortlisted analyses. We adapt Kanana Nano 2.1B Base using low-rank adaptation \citep{hu-etal-2022-lora} and a bidirectional prediction layer.\footnote{\url{https://huggingface.co/kakaocorp/kanana-nano-2.1b-base}} The training representation encodes canonical character edits and native POS markers at morpheme ends.

At inference, length-normalized edit and tag log probabilities are combined with the symbolic contextual score using development-selected weights. Context is processed in chunks ending at eojeol boundaries. Neural ranking operates on the fixed shortlist, so a candidate removed during search remains unavailable to it.

\subsection{Lexical selection from arguments}
\label{sec:lexical-selection}

Generation must sometimes identify the intended lexeme even when every morpheme and tag is supplied. The sequence \texttt{묻/VV+었/EP+다/EF} permits 물었다 \textit{mureotda} (`asked') and 묻었다 \textit{mudeotda} (`buried' or `became stained'). These contrasts reflect lexically conditioned realization ambiguity \citep{oh-etal-2026-lexically}. Argument evidence identifies the intended lexical entry, whose realization class determines the inflection \citep{stump-2001-inflectional}. Several senses can share a class and therefore require the same spelling.

K-Surf checks the ambiguous-predicate inventory before selecting a realization class. For a listed predicate, it extracts candidate argument heads, case marking, interrogative or quotative content, and lexical continuations from the available clause. This context is separate from the POS ranker's two-eojeol window. Case marking alone is insufficient: both an age being asked and a seed being buried can bear accusative marking. The lexical identity of the argument contributes to identifying the predicate.

Dictionary frame signals and argument evidence precede weaker contextual preferences. Productive auxiliaries such as 주다 \textit{juda} (`give', auxiliary) do not independently determine the reading of 묻다. Temporal heads such as 때 \textit{ttae} (`time, occasion') following an adnominal predicate are distinguished from its selected arguments.

A compact count-based model supplements these rules with training-derived argument preferences and contextual probabilities. Development data select its weights. The selected lexeme or realization class is passed to the forward engine and retained in the generation result. Spelling alternatives are recorded separately from competing lexical readings.

\section{Python library and demonstration}
\label{sec:demonstration}

K-Morph is the \texttt{kmorph} package within \texttt{k\_nlp}, containing \texttt{kpos} for morphological analysis and POS tagging and \texttt{ksurf} for surface generation. The function \texttt{kpos.analyze()} accepts a sentence and returns its eojeols with their preferred canonical morpheme--tag sequences and competing analyses. Sejong is the default annotation scheme; \texttt{pos="kaist"} or \texttt{pos="penn"} selects another scheme. The selected scheme determines the predicted boundaries, canonical forms, and POS categories.

The library is distributed on PyPI as \texttt{korean\_nlp}, while its Python import namespace remains \texttt{k\_nlp}. Installation uses \texttt{pip install korean\_nlp}; the optional Kanana dependencies are installed with \texttt{pip install 'korean\_nlp[kanana]'}. The call \texttt{k\_nlp.download()} obtains the symbolic resources for all three schemes, while \texttt{k\_nlp.download(backend="kanana")} additionally obtains their trained adapters from Zenodo and the shared pretrained backbone from Hugging Face. Downloads display progress and are cached automatically, so a model-directory argument is unnecessary for the standard workflow.

Figure~\ref{fig:python-interface} illustrates the Python interface with Kanana reranking. The returned records retain their annotation scheme and model location and can be passed directly to \texttt{ksurf.generate()}.

\begin{figure}[!ht]
\footnotesize
\begin{lstlisting}[style=python]
import k_nlp
from k_nlp.kmorph import kpos, ksurf

# Once per installation
k_nlp.download(backend="kanana")

# Default: pos="sejong"
analyses = kpos.analyze(
    (*@\textcolor{codeString}{"그는 학교에 갔다."}@*),
    backend="kanana"
)
for word in analyses:
    print(word.surface, word.morphemes)

sentence = ksurf.generate(analyses)
print(sentence.surface)

# Tagged eojeol sequences
sentence = ksurf.generate(
    (*@\textcolor{codeString}{"그/NP+는/JX 나이/NNG+를/JKO "}@*)
    (*@\textcolor{codeString}{"묻/VV+었/EP+다/EF"}@*)
)
print(sentence.surface)

# Untagged eojeol sequences
sentence = ksurf.generate(
    (*@\textcolor{codeString}{"그+는 나이+를 묻+었+다"}@*), pos=None
)
print(sentence.surface)
\end{lstlisting}
\caption{Sentence analysis and generation through \texttt{k\_nlp.kmorph}. K-POS analyzes sentences, and K-Surf generates surface forms from analysis records or supplied morpheme sequences. The example uses Kanana reranking; \texttt{pos=None} invokes tag inference for untagged input.}
\label{fig:python-interface}
\end{figure}

Generation also accepts a sentence represented as a string of morphological analyses. Spaces separate eojeols, and plus signs separate morphemes within each eojeol. For tagged strings, \texttt{pos} specifies the annotation scheme and defaults to Sejong. For untagged strings, \texttt{pos=None} invokes tag-sequence inference before realization.

K-Surf obtains lexical-disambiguation evidence from the supplied sentence, without requiring users to specify arguments separately. In the tagged example, 나이를 \textit{naireul} (`age', accusative) supports the `ask' reading of \texttt{묻/VV+었/EP+다/EF}, yielding 물었다 \textit{mureotda} (`asked'). Contextual selection identifies the realization class, and the corresponding inflectional rules produce the spelling.

Native annotation differences are preserved during generation. The sequences \texttt{나서/VV+었/EP+다/EF}, \texttt{나서/pvg+었/ep+다/ef}, and \texttt{나서/VV+었/EPF+다/EFN}, supplied under Sejong, KAIST, and Penn respectively, all generate 나섰다 \textit{naseotda} (`stepped forward'). Untagged 나서+었+다 reaches realization through inferred tags. Users can compare analyses across schemes or edit a morpheme sequence and generate its revised surface form.

The generated sentence is available through \texttt{sentence.surface}. Eojeol-level results retain spelling alternatives, competing lexical readings, selected realization classes, and decision explanations. When generation receives analysis records, their stored surface strings are ignored: spellings are recomputed from the canonical analyses and sentence context. Generation uses the symbolic grammar and compact lexical evidence without loading Kanana.

\section{Experimental evaluation}
\label{sec:evaluation}

\subsection{Data and protocol}
\label{sec:data}

Each annotation scheme uses its own training, development, and test splits. Analysis comparisons use the same reference sentence and eojeol boundaries within each corpus, with attached punctuation retained. We evaluate surface generation separately from gold morpheme--tag sequences. Appendix~\ref{app:evaluation} provides corpus sizes, preparation procedures, training settings, calibration, and scoring. Stanza provides a neural comparison for morphological analysis and POS tagging, detailed in Appendix~\ref{app:neural-comparison}.

\subsection{Morphological analysis}
\label{sec:analysis-results}

Segmentation F\textsubscript{1} measures agreement on canonical morpheme forms using the longest common subsequence within each eojeol, micro-averaged over the corpus. Exact full analysis requires the entire ordered sequence of forms and native tags to match.

As shown in Table~\ref{tab:results}, Kanana improves exact full analysis over symbolic contextual ranking by 4.80 percentage points on Sejong, 5.42 on KAIST, and 2.57 on Penn. The hybrid also exceeds the evaluated Stanza configuration across all three annotation schemes, as detailed in Appendix~\ref{app:neural-comparison}.

\begin{table}[!ht]
\centering
\footnotesize
\begin{tabular}{@{}rr cc@{}}
\toprule
Corpus & System & Seg.\ F\textsubscript{1} & Full \\
\midrule
Sejong & Rules+context & 95.69 & 89.21 \\
       & Rules+Kanana & \textbf{97.92} & \textbf{94.01} \\
\midrule
KAIST  & Rules+context & 93.09 & 79.25 \\
       & Rules+Kanana & \textbf{94.92} & \textbf{84.67} \\
\midrule
Penn   & Rules+context & 93.26 & 87.25 \\
       & Rules+Kanana & \textbf{94.69} & \textbf{89.83} \\
\bottomrule
\end{tabular}
\caption{Morphological analysis on the respective test sets (\%). Full denotes exact full-analysis accuracy.}
\label{tab:results}
\end{table}

\subsection{Surface realization}
\label{sec:realization-results}

Table~\ref{tab:gold-realization} reports generation from reference morpheme--tag sequences. The realizer constructs sentence context from those analyses, with the observed target spelling withheld. This condition evaluates generation independently of the analyzer's selection.

\begin{table}[!ht]
\centering
\footnotesize
\begin{tabular}{@{}r ccc@{}}
\toprule
Corpus & ~~Exact~~ & Variants & Coverage \\
\midrule
Sejong & 98.00 & \textbf{99.75} & 99.76 \\
KAIST & 96.69 & \textbf{99.74} & 99.75 \\
Penn & 97.88 & \textbf{98.59} & 98.59 \\
\bottomrule
\end{tabular}
\caption{Gold-input realization (\%). Variants accepts spelling alternatives of the selected reading. Coverage also includes competing lexical readings.}
\label{tab:gold-realization}
\end{table}

Exact accuracy requires the preferred spelling to match the reference. Variant-tolerant accuracy also accepts supported spelling alternatives of the selected lexical reading, such as 되었다 \textit{doeeotda} and 됐다 \textit{dwaetda} (`became'). Returned-set coverage additionally accepts a match among retained competing lexical readings. The number of returned forms varies by input.

Accepting spelling variants separates recovery of morphological content from recovery of the corpus's particular contraction choice. Lexical contrasts remain consequential: 물었다 and 묻었다 instantiate different predicates and are not counted as spelling variants.

\section{Error analysis and discussion}
\label{sec:errors}

\subsection{Candidate coverage and lexical selection}

The reference analysis occurs in the hybrid shortlists for 97.06\% of Sejong, 94.67\% of KAIST, and 94.80\% of Penn test eojeols. These are ceilings for exact analysis with the respective shortlists held fixed. Analysis errors can therefore arise during candidate construction or during contextual selection.

Generation introduces a distinct lexical decision. The revised argument processing and probability fallback reduce Sejong's first-choice failures among lexically divergent predicates from 153 to 49. The remaining cases involve 묻다 \textit{mutda} (`ask', `bury', or `become stained'; 29), 걷다 \textit{geotda} (`walk', `roll up', or `collect'; 13), and 이르다 \textit{ireuda} (`say' or `reach'; 7).

These errors reveal limits in recovering predicate--argument relations from morphology. In one sentence describing a quality showing through, 소신 \textit{sosin} (`conviction') occurs inside an earlier adnominal clause. Its lexical association incorrectly supports the communication reading of 묻다, producing 물어나왔다 for 묻어나왔다 \textit{mudeonawatda} (`showed through'). The inflection follows the selected class correctly, but the evidence was assigned to the wrong predicate.

\subsection{Missing forms and annotation discrepancies}

The missing forms in Table~\ref{tab:realization-errors} include rule failures, unsupported short forms, and annotation discrepancies.
Sejong examples include \texttt{눈물겹/VA+ㄴ/ETM}, incorrectly realized as 눈물겹은 instead of 눈물겨운 \textit{nunmulgyeoun} (`moving, touching'). The required ㅂ \textit{bieup} irregular behavior is missing from the relevant lexical coverage. For \texttt{본뜨/VV+어/EC}, the realizer produces 본따 instead of 본떠 \textit{bontteo} (`model after'), changing the supplied ending vowel. It also alters the interior of the atomic stem \texttt{걷어차/VV}, producing 걸어차거나 instead of 걷어차거나 \textit{geodeochageona} (`kick or \ldots').

\begin{table}[!ht]
\centering
\footnotesize
\begin{tabular}{@{}r ccc@{}}
\toprule
Corpus & Selection & Missing & Total \\
\midrule
Sejong & 49 & 1,034 & 1,083 \\
KAIST & 2 & 63 & 65 \\
Penn & 0 & 215 & 215 \\
\bottomrule
\end{tabular}
\caption{Remaining realization errors with supported spelling variants accepted. Selection errors retain the reference under another lexical reading; missing forms are absent from the returned set.}
\label{tab:realization-errors}
\end{table}

A targeted review identifies 76 Sejong failures in confirmed rule-error families and 216 in short-form families represented by 말야 \textit{marya} (`you know'), 아냐 \textit{anya} (`is not'), and forms ending in 스런 \textit{seureon}. Eight further records contain verified annotation mismatches. For example, 한국가정법률상담소 is paired with \texttt{한국한국가정법률상담소/NNP}, duplicating material, and another record contains the malformed entry \texttt{장년/NNG/NNG}. These discrepancies occur in both the original and cleaned XML. The remaining 734 missing-form cases are reported as unclassified failures.

\subsection{Morphology, lexical identity, and spelling}

The results distinguish three requirements for generation: a suitable canonical representation, identification of the intended realization class, and selection of a spelling variant. Correct POS labels alone do not supply all three. Case markers provide evidence about arguments, but morphological annotation does not establish which predicate governs every marked phrase. Omitted arguments can also leave lexical identity open.

Conversely, several spellings can express the same analyzed content. Counting supported contraction variants recognizes this relation while preserving lexical distinctions. A shared grammar makes these decisions inspectable: failures can be located in candidate coverage, lexical selection, realization rules, or the annotated input. Reconstruction discrepancies also provide useful evidence for corpus review, without making every mismatch an annotation error.

\section{Conclusion}
\label{sec:conclusion}

To our knowledge, K-Morph is the first Python library to combine morphological analysis, native POS tagging, and surface generation for Sejong, KAIST, and Penn Korean while preserving each scheme's morpheme boundaries, categories, and canonical forms. Its shared symbolic grammar connects canonical representations with written eojeols in both directions. Contextual ranking selects among competing analyses, while argument evidence identifies the intended lexeme and its associated realization class during generation.

The evaluation supports linguistically defined rules as a productive foundation for Korean morphological processing, complemented by neural contextual ranking. Preserving native annotation conventions makes their consequences visible throughout analysis and generation. Users can compare analyses across schemes, edit grammatical material, generate the corresponding written forms, and inspect reconstruction discrepancies. K-Morph makes these operations available through a common Python interface, supporting both practical text processing and linguistic investigation of the relation between morphological representation, lexical interpretation, and written form.

\section*{Limitations}
\label{sec:limitations}

Finite search and pruning can exclude the reference analysis before neural ranking. Direct Kanana decoding offers an alternative that can also produce accurate morphological analyses without a symbolic shortlist. K-Morph uses a shared grammar to connect analysis and generation, but this integration does not guarantee higher analysis accuracy than direct decoding.

The realizer's lexical and rule inventories remain incomplete. Argument extraction uses morphological and constructional cues rather than gold syntactic attachments. Its probability fallback supplies a preference and can select an incorrect lexical class.

Variant-tolerant evaluation accepts supported alternatives returned by the implementation. Unimplemented contractions remain errors. The targeted corpus review does not classify every missing form, and all unresolved records remain in the denominator. Absolute scores across corpora reflect different data sizes and annotation conventions. The neural comparisons establish performance for the stated implementations, training budgets, and decoding conditions.

\section*{Ethical considerations}
\label{sec:ethics}

This study reuses the Sejong corpus distributed by the National Institute of Korean Language (NIKL), the KAIST corpus developed at KAIST and accessed through UD Korean-Kaist, and the Penn Korean Treebank distributed by the Linguistic Data Consortium (LDC). No human participants or external annotators were recruited, and no new participant data were collected.


\appendix

\section{Implementation and evaluation details}
\label{app:evaluation}

Table~\ref{tab:data} reports the prepared eojeol counts. Training data provide morpheme inventories, frequency estimates, and model parameters. Development data calibrate ranking weights and support checkpoint selection under the conditions described below.

\begin{table}[!ht]
\centering
\footnotesize
\begin{tabular}{@{}lrrr@{}}
\toprule
Corpus & Train & Dev & Test \\
\midrule
Sejong & 9,180,730 & 515,907 & 433,707 \\
KAIST & 263,443 & 22,467 & 25,257 \\
Penn & 135,770 & 9,815 & 15,197 \\
\bottomrule
\end{tabular}
\caption{Eojeols in the prepared training, development, and test splits.}
\label{tab:data}
\end{table}

\paragraph{Corpus preparation}
Sejong uses document-disjoint splits containing 249 training, 15 development, and 15 test documents. Preparation decodes XML entities, normalizes Unicode and modern Hangul letter representations, and repairs identified punctuation, glyph, and annotation errors. The correction logs contain 8,315 training, 426 development, and 1,018 test edits. Unresolved discrepancies remain in their original splits. The realization audit reported here makes no additional changes to the corpus.

KAIST uses the native morpheme forms and XPOS sequences distributed in UD Korean-Kaist v2.9, retaining its published splits \citep{chun-EtAl:2018:LREC}. Adjacent tokens marked with \texttt{SpaceAfter=No} are combined to recover the written eojeol and its ordered morphemes.

Penn uses the document identifier before the file extension. Six-digit identifiers ending in 0 enter test, those ending in 9 enter development, and the remainder enter training. Older files with two-digit identifiers enter extra training once. The supplied older directory contains 33 files identical to their counterparts in the combined distribution, so these copies are deduplicated. The resulting splits contain 118 training, 9 development, and 18 test files. Source-header attachment notation determines eojeol grouping.

\paragraph{Symbolic search and ranking}
The chart uses a beam of 36. The contextual linear ranker is fitted to a deterministic sentence sample with an expected sampling rate of one eighth, using ambiguous examples whose references occur in the training shortlist. Its pairwise objective compares the reference with a competing analysis. Features use up to two eojeols on either side. The hybrid ranks the exported shortlist, retaining the symbolic first choice where required by lexical selection.

\paragraph{Kanana training}
The backbone is \texttt{kakaocorp/kanana-nano-2.1b-base}, revision \texttt{3d1ace1214dbebf52b9d2cd6f18b78857194d72b}. Rank-eight adapters are applied to query and value projections in the final twelve layers. A bidirectional prediction layer supplies separate character-edit and native-tag outputs. Training uses three epochs, a batch size of 64, and a learning rate of 0.0004. Context is divided at eojeol boundaries with a target limit of 128 surface characters.

Score weights are calibrated separately for each corpus to accommodate differences in native annotation conventions and candidate distributions. For Penn and KAIST, checkpoint and weight selection maximize development exact full-analysis accuracy, with segmentation F\textsubscript{1} breaking ties. Both select the third-epoch checkpoint. The symbolic, edit, and tag weights are 1, 0, and 2 for Penn, and 1, 2, and 2 for KAIST.

Sejong uses the completed third-epoch checkpoint. Calibration uses a sample of 46,508 development eojeols, reducing computational cost on the larger corpus. Following its original calibration protocol, the objective is the mean of segmentation F\textsubscript{1} and exact tag-sequence accuracy. The selected symbolic scale is 0.5, with edit and tag weights of 2 and 4.

\paragraph{Argument evidence}
The ambiguity inventory, frame patterns, and registered compound continuations are dictionary-derived. Lexical association resources also include AI-proposed noun and predicate judgments, used as additional evidence rather than inflectional rules.

The count-based selector learns from training eojeols whose observed spelling matches a unique realization class under the grammar. Forms compatible with multiple classes and forms unmatched by the grammar are excluded from this supervision. This yields 8,022 training examples for Sejong, 210 for KAIST, and 26 for Penn. The corresponding development sets contain 479, 10, and 1 class-distinguishing examples.

Features comprise argument heads and cases, semantic associations of argument heads, nearby canonical morphemes, and class priors. A direct argument preference requires at least three examples for the leading class and a count at least three times that of the next class, with a minimum denominator of one. Otherwise, weighted contextual probabilities supply a preference. Development data select the weights for argument, semantic, context, and prior components: 0.5, 0.5, 1, and 0.5 for Sejong; 0, 0.5, 0, and 0.5 for KAIST; and 0, 0.5, 0, and 1 for Penn. The small KAIST and Penn calibration sets limit evidence about the robustness of these choices.

Argument extraction uses finite and conditional ending cues to delimit available context. It recognizes interrogative content, additional focus particles, and nominalized expressions, and excludes specified temporal heads following adnominal predicates. This scope is independent of the POS ranker's context window. The selector receives canonical analyses and extracted context, without the target's observed spelling.

\paragraph{Realization evaluation}
No directly comparable Korean surface-generation system covering the three annotation schemes is available. Our earlier work addresses restoration in Korean learner corpora \citep{park-etal-2026-refining}. We evaluate generation from reference morpheme--tag sequences against their attested surface forms. Sentence context is constructed from the supplied analyses.

Table~\ref{tab:results} reports morphological analysis results. Table~\ref{tab:gold-realization} reports gold-input generation with the revised native-form adapters and argument selector, independently of analyzer predictions.

\paragraph{Scoring}
Every declared test eojeol remains in the evaluation. For segmentation, matched morphemes are determined by the longest common subsequence of predicted and reference canonical forms within each eojeol. Precision and recall are micro-averaged over the predicted and reference morpheme totals; F\textsubscript{1} is their harmonic mean. Exact full-analysis accuracy requires an identical ordered sequence of form--tag pairs. Shortlist coverage measures whether that complete reference sequence occurs among the candidates available to neural ranking.

For realization, exact accuracy compares the preferred string with the reference. Variant-tolerant accuracy accepts the preferred string or an ordinary spelling alternative of the selected reading. Returned-set coverage additionally checks retained competing lexical readings. A reference recovered only under a different lexical reading remains an error under the variant-tolerant criterion. Missing outputs and unresolved preferred forms count as incorrect. All realization measures use the complete test eojeol count as their denominator. Returned-set coverage permits a variable number of forms per input.

\paragraph{Software and resources}
The public Python interface is \texttt{from k\_nlp.kmorph import kpos, ksurf}, with \texttt{kpos.analyze()} and \texttt{ksurf.generate()} providing sentence analysis and generation. The \texttt{k-nlp} command-line program exposes corresponding \texttt{analyze}, \texttt{generate}, and \texttt{download} commands. Corpus preparation, training, and evaluation are separate from inference. Sentence generation returns selected lexical information and distinguishes \texttt{spelling\_alternatives} from \texttt{lexical\_readings}.

The K-NLP source code is released under the Apache License 2.0 and is available with usage documentation on GitHub.\footnote{\url{https://github.com/jungyeul/k-nlp}} The symbolic resources and trained adapters for Sejong, KAIST, and Penn are archived on Zenodo.\footnote{\url{https://doi.org/10.5281/zenodo.24697757}} The adapters share the same pretrained Kanana backbone, retrieved at the pinned revision. Generation uses the symbolic resources and compact argument models without loading Kanana. The largest compressed argument model, for Sejong, is approximately 161 KB. Neural analysis additionally loads the pretrained backbone and corpus-specific adapter. Kanana weights are distributed under CC BY-NC 4.0, and the KLUE-BERT weights used in the Stanza comparison under CC BY-SA 4.0. The source corpora and other pretrained resources retain their respective licensing conditions.

\section{Neural comparisons}
\label{app:neural-comparison}

We compare the hybrid with a pipeline trained using Stanza 1.11.1 \citep{qi-etal-2020-stanza}. Its POS tagger combines learned word embeddings, static Korean CoNLL-2017 vectors, independently trained forward and backward character language models, and fully fine-tuned \texttt{klue/bert-base} representations \citep{park-etal-2021-klue}. A learned mixture combines the twelve BERT encoder layers. The POS learning rate is 0.003, with 0.00002 for BERT. The Sejong run uses eager BERT attention.

The character-based canonical decoder adapts Stanza's lemmatizer to predict ordered morpheme forms, conditioned on the native XPOS sequence. Training supplies reference tags, and evaluation supplies predicted tags. Literal delimiters are escaped reversibly, and whole-eojeol dictionary ensembling is disabled. All three pipelines use three epochs for POS and canonical-decoder training.

All reported analysis scores use reference sentence and eojeol boundaries. Stanza outputs that cannot be aligned into a complete form--tag sequence receive an empty analysis and remain in the evaluation. This occurs for 18,442 Sejong, 800 KAIST, and 804 Penn test eojeols.

Relative to the Stanza results in Table~\ref{tab:neural-comparisons}, the hybrid improves segmentation F\textsubscript{1} by 5.63 percentage points on Sejong, 3.63 on KAIST, and 4.85 on Penn. Exact full-analysis accuracy improves by 9.02, 8.91, and 8.05 points, respectively. Differences are calculated from unrounded scores. The hybrid therefore outperforms the evaluated Stanza pipeline across all three annotation schemes. These comparisons concern the stated pretrained backbones, canonical decoders, and three-epoch training conditions. Because the systems differ in pretrained model and decoding architecture, the results do not isolate the contribution of symbolic constraints alone.

\begin{table}[!ht]
\centering
\footnotesize
\begin{tabular}{@{}lrr@{}}
\toprule
Corpus & Segmentation F\textsubscript{1} & Full analysis \\
\midrule
Sejong & 92.29 & 85.00 \\
KAIST & 91.29 & 75.76 \\
Penn & 89.84 & 81.77 \\
\bottomrule
\end{tabular}
\caption{Stanza+KLUE-BERT results on the respective test sets (\%). Full analysis requires an exact ordered sequence of canonical morphemes and native POS tags.}
\label{tab:neural-comparisons}
\end{table}

\section{Declaration of generative AI and AI-assisted technologies}

The authors used OpenAI ChatGPT and Codex to edit the
language, reorganize parts of the manuscript, clarify
the technical and mathematical exposition, and assist
with coding and implementation. The authors reviewed
and edited the resulting text and code, verified the
formal arguments and implementations, and take full
responsibility for the content of this paper.

\end{document}